%% file: root.tex
\documentclass[10pt,twocolumn,letterpaper]{article}
\usepackage{cvpr}
\input{preamble}
\usepackage{stfloats}
\usepackage{placeins}
\def\confName{CVPR}
\def\confYear{2027}
\title{\algname: Bridging Navigation and Manipulation through \\ a Learned Alignment Model}
\input{authors}
\makeatletter
\apptocmd{\@maketitle}{\input{sections/00_teaser}}{}{%
  \PackageError{vlalign}{Could not attach the teaser to the title block}{}%
}
\makeatother
\begin{document}
\maketitle
\input{sections/00_abstract}
\input{sections/01_introduction}

\input{sections/03_method}

\input{sections/04_experiments}

\input{sections/06_conclusion}
\clearpage
\input{sections/07_llm_usage}
{\small
\bibliographystyle{ieeenat_fullname}
\bibliography{references}
}
\end{document}

%% file: preamble.tex
\usepackage{multirow}
\usepackage{array}
\usepackage{colortbl}
\usepackage{pifont}
\usepackage{tabularx}
\usepackage{mathtools}
\usepackage{microtype}
\definecolor{cvprblue}{rgb}{0.21,0.49,0.74}
\usepackage[breaklinks,colorlinks,allcolors=cvprblue]{hyperref}
\usepackage[capitalize,noabbrev]{cleveref}
\newcommand{\algname}{VLAlign\xspace}

\graphicspath{{figures/}}

\newcommand{\para}[1]{\noindent\textbf{#1}\quad}
\input{tables/macros}
\newcommand{\tablefontsize}{\footnotesize}
\AddToHook{env/tabular/begin}{\tablefontsize}
\AddToHook{env/tabular*/begin}{\tablefontsize}

%% file: authors.tex
\author{%
  \large
  Xinyu He\textsuperscript{1,2}\quad
  Junxi Lai\textsuperscript{1,3\textdagger}\quad
  Yongxi Huang\textsuperscript{3\textdagger}\quad
  Renming Huang\textsuperscript{1,3}\quad
  Cewu Lu\textsuperscript{1,3}\quad
  Panpan Cai\textsuperscript{1,3}\thanks{Corresponding author.\quad
    \textsuperscript{\textdagger}Equal contribution.}\\[4pt]
  \normalsize
  \textsuperscript{1}Shanghai Innovation Institute\qquad
  \textsuperscript{2}East China Normal University\qquad
  \textsuperscript{3}Shanghai Jiao Tong University%
}

%% file: sections/00_teaser.tex
%
\begin{minipage}{\textwidth}
\centering
\captionsetup{hypcap=false}
\includegraphics[width=\linewidth]{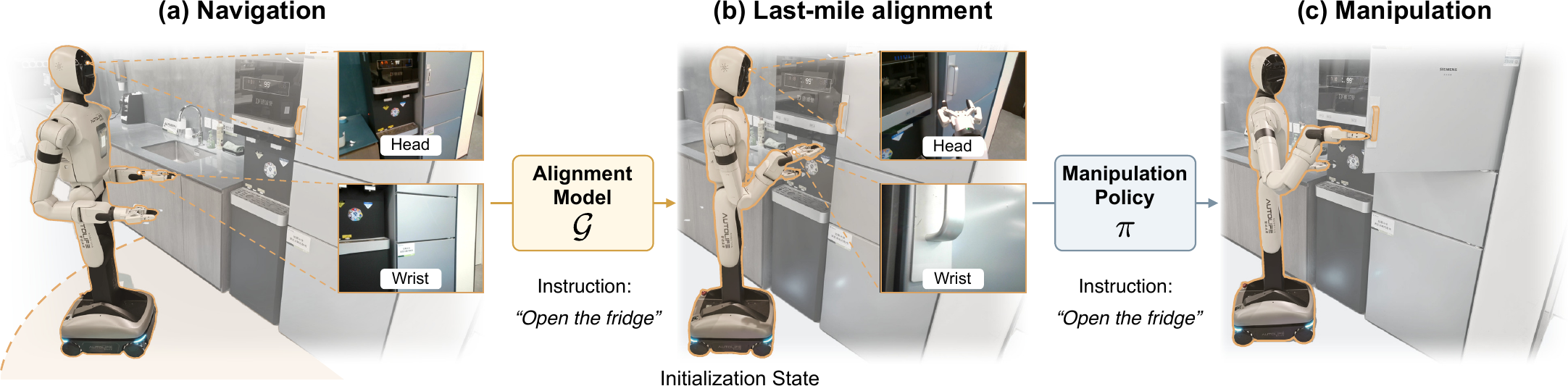}
\captionof{figure}{\textbf{Overview of a mobile manipulation system with last-mile alignment.}
(a) Navigation brings the robot near the target object.
(b) Our alignment model, \textbf{\algname}, predicts a policy-compatible whole-body initialization state.
(c) Starting from the initialization state, the manipulation policy executes the target task, e.g., \emph{``Open the fridge''}.}
\label{fig:overview}
\end{minipage}
\vspace{10pt}

%% file: sections/00_abstract.tex
\begingroup
\setlength{\parskip}{0pt}%
\patchcmd{\abstract}{\vspace*{12pt}}{\par\nobreak\vskip7pt\relax}{}{}
\renewcommand{\endabstract}{\par}

\begin{abstract}
Manipulation policies learned through imitation learning excel at dexterous tasks. However, in a mobile manipulation system, navigation rarely guarantees suitable initialization states for downstream manipulation. We introduce VLAlign, a model for last-mile alignment that predicts policy-compatible whole-body initialization states from multi-view RGB observations and task instructions. VLAlign learns directly from manipulation demonstrations without additional policy rollouts. It integrates pretrained geometric and semantic representations through multilevel Global Fusion with bidirectional feature interactions and auxiliary geometric supervision. Experiments in simulation and real-world environments demonstrate consistent improvements over strong baselines across seen and unseen scenes, with only 1.80\,s mean inference time. Beyond improving manipulation success, VLAlign further enables novel compositions of learned skills through repeated last-mile alignment and steering the behavior of frozen manipulation policies by controlling initialization states, without policy retraining.
\end{abstract}

\endgroup

%% file: sections/01_introduction.tex
\section{Introduction}
\label{sec:intro}

\input{tables/method_comparison}

Language-conditioned manipulation policies, including vision-language-action (VLA) models~\cite{physicalintelligence2025pi05} and world-action models (WAMs)~\cite{ye2026dreamzero}, have demonstrated impressive dexterity across diverse tasks.
However, their success is often confined to a narrow range of initial robot states well represented in training demonstrations~\cite{fei2025liberoplus}, which we call the policy's \emph{support region}.
Even small deviations beyond this region can substantially degrade performance.
This limitation is particularly critical in mobile manipulation, where navigation brings the robot near a target object (\cref{fig:overview}a) but rarely guarantees a suitable initial state for downstream manipulation~\cite{yang2025mobipi}.

This motivates \emph{last-mile alignment} (\cref{fig:overview}b), which aligns the whole-body configuration of a mobile manipulator to a suitable \emph{initialization state} for the manipulation policy.
Existing methods (\cref{tab:method_comparison}) rely on VLM commonsense reasoning \cite{zhang2026unilmnav,wu2025moto} or single reference images extracted from demonstrations \cite{yang2025mobipi,lee2026cllm} to guide alignment. 
However, these approaches do not explicitly account for the downstream policy's capabilities.
Other methods use policy rollouts in target scenes \cite{zhang2025momakitchen,chai2026n2m} to empirically identify the support region. 
Such approaches, however, require additional manipulation trials and often entail substantial human effort for scene resets and manual success/failure labeling.
Moreover, existing methods focus primarily on base alignment, largely overlooking arm alignment---an unfavorable arm pose may lose view of the target object, whereas proper arm alignment can improve concentration.

We introduce \algname, a \emph{whole-body alignment model} that predicts \emph{policy-compatible initialization states}, conditioned on multi-view RGB observations and task instructions.
Crucially, \algname learns directly from the downstream policy's training demonstrations, reusing their pre-contact states and associated task instructions. This allows \algname to learn the distribution of policy-compatible initialization states without additional policy rollouts or manual success/failure labeling.

Learning initialization states, however, presents distinct challenges from learning manipulation actions.
Last-mile alignment may involve large spatial displacements and substantial changes in camera viewpoints, leaving limited visual and motion continuity to exploit.
Consequently, accurate alignment requires not only precise semantic understanding of interaction targets but also strong spatial reasoning over 3D scene geometry.

To address these challenges, \algname integrates two complementary pathways built upon pretrained foundation models: a \emph{geometric pathway} based on Depth Anything 3 (DA3)~\cite{lin2025da3}, which provides {metric-aware} 3D representations, and a \emph{semantic pathway} based on Qwen3.5~\cite{qwen2026qwen35}, which grounds task instructions in visual observations.
To bridge these two pathways, we introduce multilevel \emph{Global Fusion} blocks to aggregate and fuse their intermediate features, enabling joint reasoning over task semantics and spatial geometry.
The fused features are further fed back into both pathways through gated residual connections, enabling bidirectional feature interactions.
The resulting fused representations condition a flow-matching head to generate whole-body initialization states.
We further introduce auxiliary depth and scene-flow prediction tasks to strengthen the model's geometric understanding.

We evaluate \algname on the Mobi-$\pi$ benchmark and a customized RoboCasa365~\cite{nasiriany2026robocasa365} benchmark for last-mile alignment, and real-world tasks.
\algname consistently outperforms strong baselines across atomic and composite tasks, seen and unseen scenes, and different frozen manipulation policies.
It also reduces alignment inference time by 47--60$\times$ compared with the strongest baselines.
Beyond improving task-level performance, \algname enables two additional capabilities for frozen manipulation policies.
First, \emph{compositional generalization}: repeated last-mile alignment enables a frozen policy to recombine learned skills into novel task sequences.
Second, \emph{execution control through alignment}: given unseen task instructions, \algname predicts task-specific initialization states to steer the manipulation policy's behavior, achieving substantially better results than modifying the policy instruction alone.

%% file: tables/method_comparison.tex
\begin{table*}[t]
\centering
\caption{Comparison of existing last-mile alignment methods in alignment evidence, inputs, outputs, and additional requirements.}

\begin{minipage}{0.90\textwidth}
\centering
\fontsize{6.7}{8}\selectfont
\setlength{\tabcolsep}{4.5pt}
\setlength{\aboverulesep}{0.40ex}
\setlength{\belowrulesep}{0.60ex}
\renewcommand{\arraystretch}{1.22}

\begin{tabular}{
>{\raggedright\arraybackslash}m{\dimexpr0.160\linewidth-2\tabcolsep\relax}
>{\centering\arraybackslash}m{\dimexpr0.240\linewidth-2\tabcolsep\relax}
>{\centering\arraybackslash}m{\dimexpr0.095\linewidth-2\tabcolsep\relax}
>{\centering\arraybackslash}m{\dimexpr0.080\linewidth-2\tabcolsep\relax}
>{\centering\arraybackslash}m{\dimexpr0.055\linewidth-2\tabcolsep\relax}
>{\centering\arraybackslash}m{\dimexpr0.095\linewidth-2\tabcolsep\relax}
>{\centering\arraybackslash}m{\dimexpr0.170\linewidth-2\tabcolsep\relax}
>{\centering\arraybackslash}m{\dimexpr0.105\linewidth-2\tabcolsep\relax}
}
\toprule[0.6pt]
\multirow{2}{*}{\fontsize{6.4}{7}\selectfont Method}
& \multirow{2}{*}{\fontsize{6.4}{7}\selectfont Alignment Evidence}
& \multicolumn{2}{c}{\fontsize{6.4}{7}\selectfont Input}
& \multicolumn{2}{c}{\fontsize{6.4}{7}\selectfont Output}
& \multicolumn{2}{c}{\fontsize{6.4}{7}\selectfont Additional Requirements}
\\[-1.4pt]
\cmidrule(lr){3-4}\cmidrule(lr){5-6}\cmidrule(lr){7-8}
& & {\fontsize{6.4}{7}\selectfont Multi-view}
& {\fontsize{6.4}{7}\selectfont Language}
& {\fontsize{6.4}{7}\selectfont Base}
& {\fontsize{6.4}{7}\selectfont End-effector}
& {\fontsize{6.4}{7}\selectfont Reconstruction-free}
& {\fontsize{6.4}{7}\selectfont Rollout-free}
\\[-0.6pt]
\midrule
UniLM-Nav \cite{zhang2026unilmnav}
& \multirow[c]{2}{*}{\mbox{VLM commonsense}}
& $\times$ & $\checkmark$ & $\checkmark$ & $\times$ & $\checkmark$ & $\checkmark$ \\
MoTo \cite{wu2025moto}
& & $\checkmark$ & $\checkmark$ & $\checkmark$ & $\checkmark$ & $\times$ & $\checkmark$ \\
\midrule
NavAff \cite{zhang2025momakitchen}
& \multirow[c]{2}{*}{\mbox{Policy rollouts}}
& $\times$ & $\times$ & $\checkmark$ & $\times$ & $\checkmark$ & $\times$ \\
N2M \cite{chai2026n2m}
& & $\times$ & $\times$ & $\checkmark$ & $\times$ & $\checkmark$ & $\times$ \\
\midrule
CLLM \cite{lee2026cllm}
& \multirow[c]{2}{*}{\mbox{Reference images}}
& $\checkmark$ & $\checkmark$ & $\checkmark$ & $\times$ & $\checkmark$ & $\checkmark$ \\
Mobi-$\pi$ \cite{yang2025mobipi}
& & $\checkmark$ & $\times$ & $\checkmark$ & $\times$ & $\times$ & $\checkmark$ \\
\midrule
\rowcolor[rgb]{0.98431,0.93333,0.89412}
\rule[-2.5pt]{0pt}{11pt}\textbf{\algname{} (ours)}
& \mbox{Policy demonstrations} 
& $\checkmark$ & $\checkmark$ & $\checkmark$ & $\checkmark$ & $\checkmark$ & $\checkmark$ \\
\bottomrule[0.6pt]
\end{tabular}
\end{minipage}

\vspace{-10pt}

\label{tab:method_comparison}
\end{table*}

%% file: sections/03_method.tex
\section{Related Work}
\label{sec:related}

\para{Policy Mobilization.}Policy mobilization~\cite{yang2025mobipi} aims to align a mobile manipulator with suitable \emph{base poses} for downstream manipulation. Existing approaches (\cref{tab:method_comparison}) differ in their alignment mechanisms. VLM-based methods (UniLM-Nav~\cite{zhang2026unilmnav}) leverage language-model {commonsense} to infer task-relevant base poses. Rollout-based methods (NavAff~\cite{zhang2025momakitchen} and N2M~\cite{chai2026n2m}) learn alignment from successful and failed policy executions, requiring additional manipulation trials. Reference-based methods, such as Mobi-$\pi$~\cite{yang2025mobipi} and CLLM~\cite{lee2026cllm}, use demonstration images to guide alignment, and Mobi-$\pi$ also requires scene reconstruction to produce candidate target views. In contrast, \algname directly learns policy-compatible initialization states from the same demonstrations used to train the downstream policy, without additional rollouts or scene reconstruction.

\para{Whole-body Alignment.}Fewer approaches consider both base and arm alignment. MoTo~\cite{wu2025moto} uses VLM reasoning to determine key points of object interaction thus alignment motion, but is not grounded in a policy. {MobileWAM~\cite{fan2026mobilewambridgingworldaction} learns joint base-arm actions, implicitly learning alignment through a mixture of experts (MOE), but requires extended demonstrations.} In contrast, \algname reuses the policy's training demonstrations, and does not requires additional demonstrations {or retraining the policy}.

\para{Semantic--Geometric Feature Fusion.}Recent methods explore two directions for integrating semantic and geometric representations. 
VG-LLM~\cite{zheng2025vgllm} and SpaceMind~\cite{zhao2025spacemind} fuse geometry features of VGGT-based encoders~\cite{wang2025vggt}  into visual tokens before language-model processing. 
Conversely, I-Perceive~\cite{huang2026iperceive} incorporates semantic features extracted from a language model into a VGGT-based geometric pathway. 
Unlike these primarily unidirectional fusion strategies, \algname introduces multilevel Global Fusion blocks that jointly aggregate semantic and geometric features and write the fused representations back to both pathways, enabling bidirectional feature interactions.

\begin{figure*}[t]
\centering
\includegraphics[width=\textwidth]{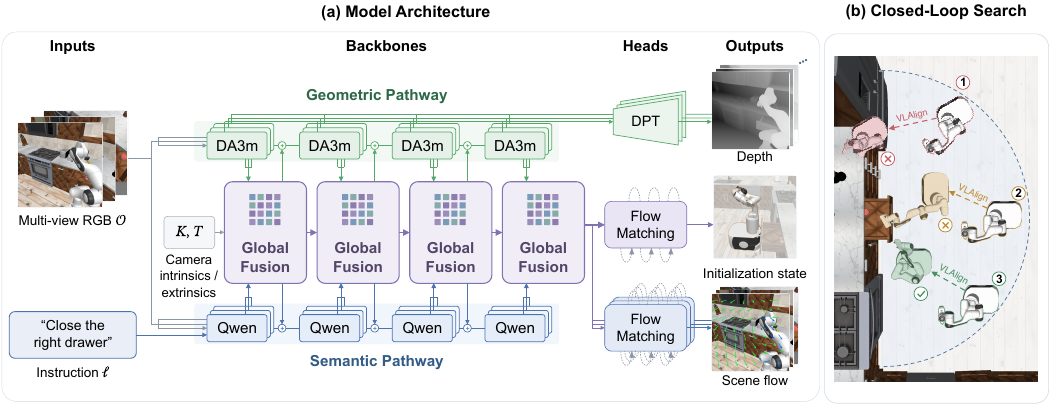}
\caption{\textbf{Overview of \algname.}
(a) Geometric and semantic pathways extract multi-modal features from multi-view RGB observations and language instructions, which are integrated through multilevel Global Fusion with bidirectional feature interactions, to predict whole-body initialization states. Depth and scene-flow prediction provide auxiliary supervision.
(b) Closed-loop search iteratively predicts and validates initialization states until a feasible solution is found.}
\vspace{-10pt}

\label{fig:architecture}
\end{figure*}

\section{Methodology}
\label{sec:method}
We consider a mobile manipulation system comprising three stages (\cref{fig:overview}).
\emph{Navigation} (\cref{fig:overview}a) brings the robot near the target object with its heading directed toward it.
A \emph{last-mile alignment} model $\mathcal{G}$ (\cref{fig:overview}b) then predicts a whole-body initialization state $\mathbf{y}$ within the support region of a frozen manipulation policy $\pi$, conditioned on the visual observations $\mathcal{O}_0$ and the task instruction $\ell$.
The predicted state is validated and executed through standard motion planning and trajectory-following control.
Once the target configuration is reached, control is transferred to the frozen policy $\pi$ for \emph{manipulation} (\cref{fig:overview}c).
For tasks performed at a single location, this three-stage sequence is executed only once.
For composite tasks requiring movement between distant locations, however, navigation and last-mile alignment are repeated before subsequent manipulation stages.

\subsection{Data Collection} \label{sec::data}
 
We construct training data for \algname using multi-view observations collected from the target environment and policy initialization states extracted from the demonstration dataset $\mathcal{D}_{\pi}$ of the frozen manipulation policy.

\para{Output initialization state.}For each successful trajectory $\mathbf{x}(t)\in \mathcal{D}_{\pi}$, we extract the \emph{pre-contact state} as the initialization state label. Particularly, we identify the first gripper--object contact time $t_c$ and trace backward along the trajectory for an empirically chosen backoff distance $r$, measured in end-effector translation. 
The base and end-effector poses at backed-off state are then expressed in the robot's current base frame, yielding the label of the model output: 
\begin{equation}
    \mathbf{y^{*}} = (\mathbf{p}_b^{*}, \mathbf{p}_e^{*}),
    \quad
    \mathbf{p}_b^{*} \in SE(2), \quad
    \mathbf{p}_e^{*} \in SE(3),
\end{equation}
where $\mathbf{p}_b^{*}$ specifies the mobile-base 2D position and heading, and $\mathbf{p}_e^{*}$ specifies the 6D end-effector pose.

\para{Input observations.}Coupled with each $\mathbf{y}^{*}$, we collect a few input observations $\mathcal{O}_0$'s to form multiple training samples, each by executing object-centric navigation and perturbing the resulting base and arm configurations. For each sample, we collect the camera observations to form $\mathcal{O}_0 = \{(I_v^0, K_v, T_v)\}_{v=1}^{V}$, where $I_v^0$ is the RGB image of the $v_{th}$ view, $K_v$ are the camera intrinsics, and $T_v \in \mathrm{SE}(3)$ is the camera pose relative to the first camera's frame.

Each training sample is thus a triplet $(\ell, \mathcal{O}_0, \mathbf{y}^{*})$, with the task instruction $\ell$ inherited from the policy demonstration. We generate 8--20 samples per demonstration, depending on the size of the mobile manipulation workspace.

\subsection{Model Architecture}
\label{sec:model}
Given a task instruction $\ell$ and calibrated multi-view observations $\mathcal{O}_0$, \algname predicts a whole-body initialization state, $\hat{\mathbf{y}}$. \cref{fig:architecture} illustrates the model architecture of \algname.

\subsubsection{Pretrained Pathways}
\para{Geometic Pathway.}We adopt DA3METRIC~\cite{lin2025da3} to extract metric geometric features from RGB observations. Each camera view is processed \emph{independently} by a shared 24-block vision transformer. We extract image tokens $D_{v,s}$ from view $v$ after transformer blocks $\{4,8,16,24\}$, each corresponding to a fusion stage $s$. 

\para{Semantic Pathway.}We adopt Qwen3.5-0.8B~\cite{qwen2026qwen35} to extract task-conditioned semantic features. Each camera image is paired with the task instruction $\ell$ and processed \emph{independently} using shared model weights. We extract image tokens $Q_{v,s}$ and text tokens $T_{v,s}$ from Qwen's transformer blocks $\{4,8,16,24\}$, matching those of the geometric pathway.

\subsubsection{Global Fusion}

Global Fusion bridges the two pathways to perform joint reasoning. It serves three purposes: (1) multi-view fusion across camera views, (2) multi-modal fusion between geometric and semantic features, and (3) bidirectional feature interaction between the pretrained pathways.

\para{Multilevel feature extraction.}We insert a Global Fusion block at each of the four fusion stages. At stage $s$, we extract DA3m image tokens $D_{v,s}$, Qwen image tokens $Q_{v,s}$, and Qwen text tokens $T_{v,s}$ from each view $v$. We encode per-view camera intrinsics and extrinsics and add them to the corresponding image tokens to provide spatial context across views.

\para{Cross-view and cross-modal fusion.}We concatenate the projected tokens across all views and apply joint self-attention:

\begin{equation}
    F_s = \operatorname{GlobalFusion}_s
    \left(
    \operatorname{Concat}_{v=1}^{V}
    [D_{v,s},Q_{v,s},T_{v,s}]
    \right).
    \label{eq:global_fusion}
\end{equation}

The output $F_s=[f_{1,s},\ldots,f_{V,s}]$ contains fused tokens for all views. Joint attention enables interactions across both modalities and views, with camera embeddings providing spatial context. This avoids explicitly alternating attention patterns like in VGGT~\cite{wang2025vggt}.

\para{Bidirectional feature interaction.}At the first three stages, fused features are written back into both pathways through gated residual connections:
\begin{equation}
    X_{v,s} \leftarrow X_{v,s}
    + \alpha_s^X f_{v,s}^X,
    \quad X\in\{D,Q,T\}.
    \label{eq:fusion_writeback}
\end{equation}
Here, $f_{v,s}^X$ denotes the corresponding fused token group. The gates $\alpha_s^X$ are initialized to $0$ for DA3m and $10^{-3}$ for Qwen, and learned jointly with the model. This bidirectional interaction allows subsequent pre-trained blocks to refine their representations using information from both pathways.

\subsubsection{Prediction Heads}
\label{sec:prediction_heads}

\algname uses three prediction heads.

\para{Alignment head.}It predicts the whole-body initialization state $\hat{\mathbf{y}}$, by aggregating features from all four Global Fusion stages, and conditioning a flow-matching model through cross-attention~\cite{lipman2023flow}  to model multi-modal distributions. Starting from Gaussian noise, it uses a flow network $u_\theta^y$ to predict a velocity field over normalized vector representation of $\mathbf{y}$, conditioned on the multi-level fused features $F=\{F_s\}_{s=1}^{4}$, and aggregates the velocities to predict $\hat{\mathbf{y}}$. 

\para{Depth head.}It reuses DA3m's pretrained DPT decoder to predict metric depth independently for each camera view.

\para{Scene-flow head.}We introduce scene-flow prediction as an auxiliary task to strengthen the model's geometric understanding. Scene flow represents 3D scene-point displacements in each camera's coordinate frame, induced by both camera motion and robot motion. This task encourages the model to understand scene geometry changes during the transition to the target initialization state. The head operates on per-view Global Fusion features and adopts conditional flow matching for pre-view scene-flow prediction.

\subsection{Training Tasks}
\label{sec:learning_objectives}

We jointly train \algname with three tasks.

\para{Alignment and scene-flow prediction.}Both tasks are trained with conditional flow matching. 
Let $\mathbf{y}^*$ denote the ground-truth initialization state in its normalized vector representation, and let $\boldsymbol{\epsilon}\sim\mathcal{N}(0,I)$ be Gaussian noise. For $t\sim\mathcal{U}(0,1)$, we construct an interpolated sample,
$
    \mathbf{y}_t =
    (1-t)\boldsymbol{\epsilon}
    + t\mathbf{y}^*.
$
The training loss is thus:
\begin{equation}
\mathcal{L}_{y} =
\mathbb{E}_{\mathbf{y}^*,\boldsymbol{\epsilon},t}
\left[
\left\|
u_\theta^y(\mathbf{y}_t,t\mid F)
-
(\mathbf{y}^*-\boldsymbol{\epsilon})
\right\|_2^2
\right].
\label{eq:handoff_flow_loss}
\end{equation}
The scene-flow head is trained analogously, with its flow-matching loss aggregated across views denoted by $\mathcal{L}_{sf}$.

\para{Depth prediction.}Following DA3m, we supervise depth prediction with a masked $L_1$ loss, $\mathcal{L}_d$, averaged over valid pixels across all camera views.

\para{Overall objective.}The complete training loss is thus:
\begin{equation}
    \mathcal{L}
    =
    \mathcal{L}_{y}
    + \lambda_{sf}\mathcal{L}_{sf}
    + \lambda_d\mathcal{L}_{d},
    \label{eq:total_loss}
\end{equation}
where $\lambda_{sf}$ and $\lambda_d$ balance the auxiliary geometric objectives. These objectives encourage the fused representations to retain spatial information while learning task-conditioned whole-body alignment.

\subsection{Closed-Loop Search}
\label{sec:runtime}

During execution, \algname searches for a feasible whole-body initialization state through repeated predictions and feasibility checks (\cref{fig:architecture}b).
Given the current observations $\mathcal{O}$ and instruction $\ell$, \algname predicts a initialization state $\hat{\mathbf{y}}$. A motion planner then searches for a collision-free whole-body path to the state. If a feasible path is found, the robot executes it using a whole-body controller; upon reaching the state, it hands control over to the frozen manipulation policy $\pi$.
Otherwise, if a collision-free path cannot be found, the robot randomly samples a nearby, collision-free and object-facing location to explore. It navigates to this location and repeatedly queries \algname with new observations {gathered along the way}. Exploration terminates once a feasible initialization state is found or the query budget is exhausted.

%% file: sections/04_experiments.tex
\section{Experiments}
\label{sec:experiments}
\label{sec:results}
\begin{figure}[!t]
\centering
\includegraphics[width=\linewidth]{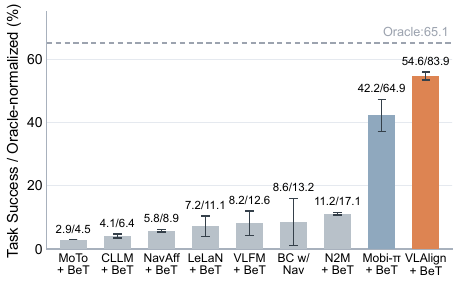}
\caption{Performance comparison on the {Mobi-$\pi$ benchmark.} Error bars show 95\% Wilson confidence intervals.} 
\vspace{-10pt}

\label{fig:mobipi}
\end{figure}

\begin{figure*}[!t]
\centering
\includegraphics[width=0.95\textwidth]{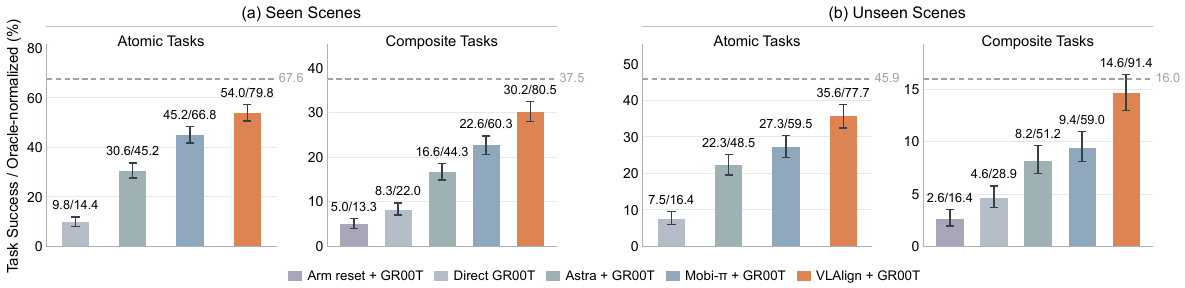}
\caption{Performance comparison on our customized {RoboCasa365 benchmark.} Error bars show 95\% Wilson confidence intervals. Dashed lines indicate oracle performance.}
\vspace{-10pt}

\label{fig:robocasa}
\end{figure*}

\begin{figure}[!t]
\centering
\includegraphics[width=0.9\linewidth]{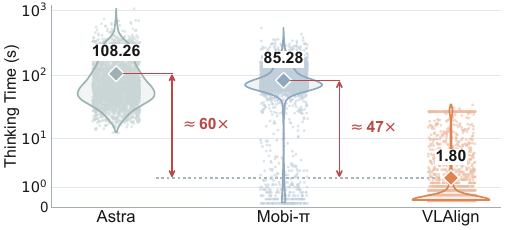}
\caption{{Total thinking time of alignment methods per evaluation episode.} Diamonds denote means.}
\vspace{-10pt}

\label{fig:efficiency}
\end{figure}

We conduct comprehensive experiments to evaluate \algname for mobile manipulation. Specifically, we investigate five questions: 
(1) How does \algname compare with existing methods for last-mile alignment?
(2) How well does \algname generalize to unseen environments?
(3) How effectively does \algname perform and generalize in real-world settings?
(4) What additional capabilities does whole-body alignment enable for frozen manipulation policies beyond improving task execution?
(5) What design choices enabled these advancements?

\subsection{Comparisons on the \texorpdfstring{Mobi-$\pi$}{Mobi-pi} Benchmark}
\label{sec:e1}

We first evaluate \algname on the Mobi-$\pi$ benchmark~\cite{yang2025mobipi}, which has been widely used to evaluate policy mobilization and whole-body alignment methods.

\para{Settings.}Built upon RoboCasa~\cite{nasiriany2024robocasa}, the Mobi-$\pi$ benchmark provides 5 kitchen layouts for training and 5 unseen layouts for evaluation. It includes 5 atomic tasks, each with 300 MimicGen~\cite{mandlekar2023mimicgen} expert demonstrations collected across the training scenes. The benchmark also provides task-specific Behavior Transformer (BeT)~\cite{shafiullah2022behavior} as the manipulation policies.
Each evaluation episode starts with the robot randomly spawned at a location in the scene. The robot navigates toward the target object using the simulator-provided navigation function, performs last mile alignment and hands off to the manipulation policy. Evaluation directly measures end-to-end task success, including the subsequent manipulation stage. Episodes that fail to complete the task within the predefined execution-step budget are counted as failures. 3 random seeds are used for both training and evaluation.

To train \algname, we sample 15 perturbed navigation termination states from each policy demonstration to generate input observations, yielding a dataset of around 22k samples. Initialization-state labels are extracted from the demonstrated trajectories, as described in \cref{sec::data}. Depth images and scene-flow labels are directly obtained from the simulator. We train \algname using AdamW~\cite{loshchilov2019decoupledweightdecayregularization} for 240 epochs, with 5 warmup epochs~\cite{goyal2017accurate} and a batch size of 128.
At inference time, \algname predicts the base and end-effector (EEF) poses. These poses are checked via damped least-squares inverse kinematics (IK)~\cite{wampler1986ik} and collision tests, and executed through operational-space control~\cite{khatib1987operational}. We further use closed-loop initialization-state search with a budget of 100 queries, querying \algname after every 1\,cm of base travel. 

\para{Baselines.}We compare \algname against five categories of baselines:
(1) \emph{Vision-language navigation (VLN) methods}, including LeLaN~\cite{hirose2024lelan} and VLFM~\cite{yokoyama2024vlfm}, which perform vision-language-guided navigation toward target objects;
(2) \emph{VLM-based alignment methods}, represented by MoTo~\cite{wu2025moto}, which leverages VLM commonsense reasoning to identify object interaction keypoints and guide alignment;
(3) \emph{Reference-based methods}, represented by Mobi-$\pi$~\cite{yang2025mobipi}, which employs Bayesian optimization to search for base poses whose resulting observations best match reference images from demonstrations;
(4) \emph{Rollout-based methods}, including NavAff~\cite{zhang2025momakitchen} and N2M~\cite{chai2026n2m}, which estimate the support region of a manipulation policy through success and failure observed in policy rollouts;
and (5) \emph{Joint navigation-and-manipulation methods}, represented by BC w/ Nav implemented in~\cite{yang2025mobipi}, a behavior-cloning baseline that uses a Behavior Transformer (BeT) to jointly learn navigation and manipulation from additional demonstrations.
We additionally include (6) an \emph{Oracle} method, which initializes the robot at the ground-truth demonstration starting pose\footnote{RoboCasa uses a fixed rule to sample the starting poses of demonstrations. We reuse this rule to sample oracle poses.}, representing an empirical upper bound on the performance achievable with the frozen manipulation policies. 
We directly adopt the results of LeLaN, VLFM, BC w/ Nav, and Mobi-$\pi$ reported in the Mobi-$\pi$ paper~\cite{yang2025mobipi}. For the remaining baselines, we retrain and re-evaluate the methods, strictly following their open-source implementations for data collection and training. All methods are evaluated using the same protocol as in~\cite{yang2025mobipi}.

\para{Metrics.}Apart from \emph{success rate}, which measures the portion of succeeded trials, we also report the relative performance of all methods w.r.t the \emph{Oracle} method, which we refer to as \emph{oracle-normalized success}.

\para{Results.}\cref{fig:mobipi} shows that \algname + BeT achieves a $54.6\%$ mean absolute success rate, significantly outperforming all baselines, including Mobi-$\pi$~\cite{yang2025mobipi}. When normalized with the $65.1\%$ oracle performance, this gives $83.9\%$ performance relative to the empirical upper bound.
These results suggest that learning from a set of shared demonstrations with the policy can significantly improve alignment quality, while avoiding the requirement of expensive manipulation rollouts or scene reconstruction.

\subsection{Expanded Evaluation on RoboCasa365 Scenes}
\label{sec:mobilization}
\label{sec:robocasa}
Next, we construct a larger-scale benchmark based on RoboCasa365~\cite{nasiriany2026robocasa365}, extending evaluation to a language-conditioned, multi-task policy across many atomic and composite tasks in various seen and unseen scenes.

\para{Settings.}Our benchmark comprises 49 mobile manipulation tasks: 17 Atomic tasks involving a single manipulation skill and 32 Composite tasks requiring navigation between multiple manipulation stages. The \emph{Seen} scene split contains the 10 training scenes, each with a distinct layout, while the \emph{Unseen} split contains 50 new scenes with unseen layouts.
The manipulation policy is GR00T~\cite{nvidia2025groot}, a language-conditioned, multi-task manipulation policy trained on 500 demonstrations per task.
To train \algname, for each demonstration, we sample 9 input observations using the method in \cref{sec::data}, comprising a training set of around 262k samples.
The remaining training settings for \algname follow those used on the Mobi-$\pi$ benchmark.

Following the Mobi-$\pi$ evaluation protocol~\cite{yang2025mobipi}, each episode starts with navigation from the random start location to the target object.
Navigation terminates within 1\,m of the object, after which alignment prepares the initialization state for the frozen GR00T policy. Navigation is reactivated when the distance between consecutive operation locations exceeds 1.5\,m.

\para{Baselines.}We compare our method (\emph{\algname{} + GR00T}) with the following baselines:
(1) \emph{Direct GR00T}, which, after the initial-phase navigation, directly executes the VLA policy, generating both navigation and manipulation controls;
(2) \emph{Arm reset + GR00T}, which, after each navigation, reset the arm to its nominal configuration before manipulation;
(3) \emph{Mobi-$\pi$ + GR00T}, which uses Bayesian optimization to select a base pose for alignment, and requires scene reconstruction;
(4) \emph{Astra + GR00T}, which uses GPT-6 Astra to align whole-body poses in a closed loop, guided by visual observations and reference images from policy demonstrations.
We also include (5) \emph{Oracle + GR00T}, which directly goes to a demonstration starting pose before manipulation, producing an empirical performance upper bound, relative to which we measure \emph{oracle-normalized success}.

\para{Results.}As shown in \cref{fig:robocasa}, \algname achieves the highest success rate across all settings.

On seen scenes, Direct GR00T only achieves 9.8\% and 8.3\% success on Atomic and Composite tasks, reflecting the challenges brought by disturbances on object placements and navigation terminal states.
Last-mile alignment with \algname{}, Mobi-$\pi$, or Astra substantially improves GR00T's performance, showing the importance of the alignment stage.
\algname{} brings the greatest improvements, achieving success rates of 54.0\% and 30.2\%, corresponding to 79.8\% and 80.5\% oracle-normalized success. 
These results represent gains of 44.2 and 21.9 percentage
points over Direct GR00T, and 8.8 and 7.6 percentage points
over the strongest baseline, Mobi-$\pi$, on atomic and
composite tasks, respectively.
These results support the effectiveness of policy-aligned training.

On unseen scenes, absolute performance decreases for all methods, reflecting the challenges of cross-scene generalization.
Nevertheless, \algname remains the best-performing method, achieving 35.6\% success on Atomic tasks and 14.6\% on Composite tasks.
In terms of oracle-normalized success, its performance remains close to that in seen scenes on Atomic tasks (77.7\% versus 79.8\%) and even increases on Composite tasks (91.4\% versus 80.5\%).
By comparison, Mobi-$\pi$'s oracle-normalized success decreases from 66.8\% to 59.5\% on Atomic tasks and from 60.3\% to 59.0\% on Composite tasks.
These results show \algname's robustness of its alignment quality to cross-scene distribution shifts.

\para{Thinking time.}Noticably, \algname achieved stronger performance with greatly reduced thinking time. \cref{fig:efficiency} compares the total thinking time consumed per evaluation episode, measured on RTX 4090 at batch size 1. 
VLAlign uses only 1.80 s on average, versus 85.28\,s for Mobi-$\pi$ and 108.26\,s for Astra, corresponding to 47× and 60× lower thinking time, respectively.

\subsection{Real-World Experiments}
\label{sec:realworld}

\begin{figure*}[!t]
\centering
\includegraphics[width=0.95\linewidth]{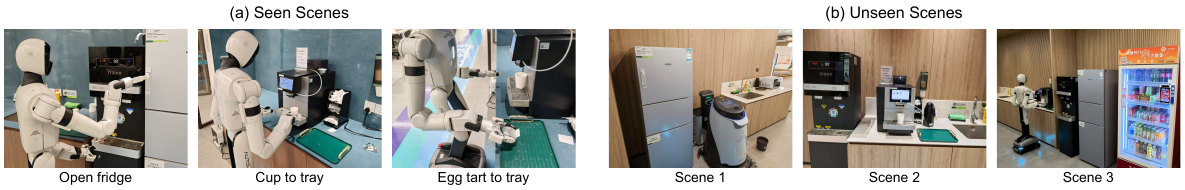}
\caption{{Real-world settings.}
(a) Seen office lounge used for training and evaluation.
(b) Three unseen scenes used only for evaluation.}
\vspace{-10pt}

\label{fig:realworld_setup}
\end{figure*}

\begin{figure}[!t]
\centering
\includegraphics[width=\linewidth]{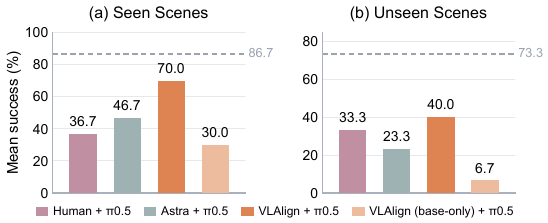}
\caption{Comparison of {real-world performance.}
Bars represent mean success rates across three evaluation tasks. 
Dashed lines indicate oracle performance.}
\vspace{-10pt}

\label{fig:realworld_performance}
\end{figure}

Next, we evaluate \algname on a wheeled humanoid robot in real-world environments (\cref{fig:realworld_setup}). 

\para{Settings.}We use an office lounge as the Seen environment, where we include three tasks: opening a refrigerator, transferring a cup from a coffee machine to a tray, and placing an egg tart on a tray, with 200 demonstrations per task. We further evaluate on three Unseen environments without demonstrations.
We use a $\pi_{0.5}$ policy~\cite{physicalintelligence2025pi05}, fine-tuned on our demonstrations, as the frozen manipulation policy. To train \algname, we collect input observations and initialization-state labels following \cref{sec::data}. Depth supervision is obtained by calibrating DA3m predictions with the robot's chest-mounted RGB-D camera, while scene-flow labels are derived from optical flow and depth.

\para{Baselines.}We compare against \emph{Astra + $\pi_{0.5}$}, which uses GPT-6 Astra for alignment; \emph{Human + $\pi_{0.5}$}, where a human expert manually moves the robot to a familiar initialization pose; and an \emph{Oracle} method, which uses the most representative initialization state from demonstrations. We also evaluate \algname (base-only), which predicts only base alignment while keeping the torso and arms fixed, to assess the importance of whole-body alignment.

\para{Results.}As shown in \cref{fig:realworld_performance}, \algname achieves 70\% success in the Seen environment, outperforming Astra (46.7\%) and human-assisted alignment (36.7\%). In the Unseen environments, \algname maintains the highest success rate of 40\%, demonstrating generalization across real-world scenes. Notably, \algname (base-only) achieves only 30\% and 6.7\% success in Seen and Unseen environments, corresponding to 40.0 and 33.3 percentage-point drops from the full method. This highlights the importance of jointly aligning the base and arm configurations.

\subsection{Compositional Generalization}
\label{sec:generalization}
\label{sec:composition}

In this section, we investigate whether \algname enables a frozen manipulation policy to compose previously learned atomic skills into unseen task sequences.
In our RoboCasa365 benchmark, we construct 8 novel composite tasks, each comprising 2--7 seen subtasks. We compare \emph{\algname + GR00T} against \emph{GR00T} without alignment and \emph{Astra + GR00T}.
For all methods, the robot arm is reset to its nominal configuration between subtasks.
Each task is evaluated across both the 10 Seen scenes and 50 Unseen scenes.
We report \emph{full-task success}, which requires completing all subtasks in sequence, and \emph{task progress}, measured as the fraction of subtasks completed before the first failure. 

\begin{figure}[!t]
\centering
\includegraphics[width=\linewidth]{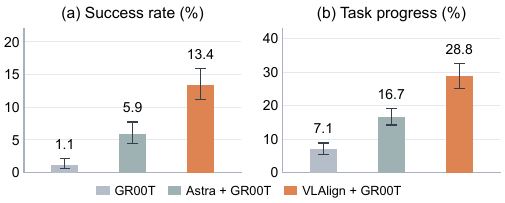}
\caption{Performance of {compositional generalization on 8 unseen composite tasks.}
(a) Mean full-task success rate and (b) mean task progress. Error bars indicate 95\% Wilson confidence intervals.}
\label{fig:composition}
\vspace{-10pt}

\label{fig:generalization}
\end{figure}

\para{Results.}As shown in \cref{fig:composition}, direct GR00T execution only achieves 1.1\% full-task success and 7.1\% task progress on average.
This is because the execution of a preceding skill can leave the robot in a state poorly suited for initializing the next.
Repeated alignment mitigates this mismatch by repositioning the robot into policy-compatible initialization states.
By learning policy-compatible alignment, \algname performs significantly better than Astra's commonsense-based alignment.
Overall, \algname achieves 13.4\% full-task success
and 28.8\% mean task progress, compared with 5.9\%
and 16.7\% for Astra.
These results show that \algname provides an effective interface for composing frozen manipulation skills beyond their demonstrated task sequences. See also per-task results in the Appendix.

\subsection{\algname{} Prompting as Execution Control}
\label{sec:execution_control}

\begin{figure}[!t]
\centering
\includegraphics[width=\linewidth]{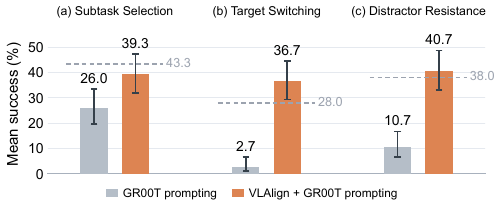}
\caption{{Performance of \algname prompting as execution control}.
Bars represent mean success rates. Error bars indicate 95\% Wilson confidence intervals. Dashed lines indicate oracle performance.}
\vspace{-10pt}

\label{fig:language}
\end{figure}

We further investigate whether alignment can serve as a control interface for manipulation policies. In our RoboCasa365 benchmark, we replace the original task instruction $\ell$ with an unseen instruction $\ell'$, which is provided to both GR00T and \algname. We then evaluate the success rate of the new task specified by $\ell'$.
We evaluate the following three settings (\cref{fig:language}):

\para{Subtask selection.}$\ell'$ specifies a particular operation from a multi-step task $\ell$. 
For example, for the original task \emph{``Pick up the cup and bowl from the counter, place them in the dishwasher, and close the dishwasher door''}, the new task selects between sub-tasks for picking up the cup or the bowl.

\para{Target switching.}$\ell'$ specifies a particular or different target object from $\ell$. 
For example, for the original task \emph{``Close the fridge doors.''}, the new task further specifies the left or the right door.

\para{Distractor resistance.}The scenes contain multiple familiar objects seen during training, while the coexistence of these objects is unseen, requiring distractor resistance despite the policy receives a correct, seen instruction. 

\para{Results.}\cref{fig:language} compares the performance of prompting \algname + GR00T with the modified instruction $\ell'$ against prompting GR00T alone. 
Direct GR00T prompting is ineffective, achieving only 2.7\% success in the target switching settings and 10.7\% success in the distractor resistance setting. This is due to the distribution shifts caused by the unfamiliar instructions and object combination.
In contrast, \algname + GR00T prompting effectively steers the behavior of the policy, by preparing the robot to observation views near the correct targets, helping to focus execution and resist distractions. Notably, \algname even outperforms the oracle method under the target switching and distractor resistance settings, which instead poses the wrist camera at a nominal frontal view. This further validates the importance of precise arm alignment.

\subsection{Ablation Studies}
\label{sec:ablations}

\input{tables/ablations}

As shown in \cref{tab:ablation_model}, each core design of \algname contributes to the overall performance, improving the success rate from 35.9\% to 55.7\%. Global Fusion improves performance by enabling semantic-geometric feature interaction, while combining depth and scene-flow supervision further strengthens geometric reasoning. Notably, closed-loop handoff search provides an additional 7.6 percentage-point gain, showing the importance of feasibility-aware planning.

%% file: tables/ablations.tex
\begin{table}[!t]
\centering
\caption{Ablation studies of \algname on the Mobi-$\pi$ benchmark. Values in parentheses indicate percentage-point gains from the base.}

\fontsize{10}{8}\selectfont
\renewcommand{\tablefontsize}{\fontsize{7}{9}\selectfont}
\definecolor{ablationBest}{HTML}{FFF0E2}
\definecolor{ablationGainColor}{HTML}{327D55}
\definecolor{ablationLoss}{HTML}{A75550}
\definecolor{ablationMuted}{HTML}{879099}
\newcommand{\ablationYes}{\ding{51}}
\newcommand{\ablationNo}{\textcolor{ablationMuted}{---}}
\newcommand{\ablationGain}[1]{\textcolor{ablationGainColor}{(+#1)}}
\renewcommand{\arraystretch}{1.15}
\setlength{\aboverulesep}{0.6pt}
\setlength{\belowrulesep}{1pt}
\newcommand{\ablationRows}{

\toprule
\multicolumn{3}{c}{Architecture} &
\multicolumn{2}{c}{Auxiliary tasks} & & & \\

\cmidrule(lr){1-3}\cmidrule(lr){4-5}
\addlinespace[2pt]

\makecell[c]{Per-view} &
\makecell[c]{DA3} &
\makecell[c]{Global\\Fusion} &
\makecell[c]{Depth} &
\makecell[c]{Scene\\flow} &
\makecell[c]{Close-Loop\\Search} &
\multicolumn{2}{c}{\makecell[c]{Success\\rate (\%)}} \\

\addlinespace[2pt]
\midrule

\ablationNo & \ablationNo & \ablationNo & \ablationNo & \ablationNo & \ablationNo & 35.87 & \\
\ablationYes & \ablationNo & \ablationNo & \ablationNo & \ablationNo & \ablationNo & 41.33 & \ablationGain{5.47} \\
\ablationYes & \ablationYes & \ablationNo & \ablationNo & \ablationNo & \ablationNo & 44.80 & \ablationGain{8.93} \\
\ablationYes & \ablationYes & \ablationYes & \ablationNo & \ablationNo & \ablationNo & 46.13 & \ablationGain{10.27} \\
\ablationYes & \ablationYes & \ablationYes & \ablationYes & \ablationNo & \ablationNo & \textcolor{ablationLoss}{44.00} & \ablationGain{8.13} \\
\ablationYes & \ablationYes & \ablationYes & \ablationNo & \ablationYes & \ablationNo & \textcolor{ablationLoss}{43.87} & \ablationGain{8.00} \\
\ablationYes & \ablationYes & \ablationYes & \ablationYes & \ablationYes & \ablationNo & 48.13 & \ablationGain{12.27} \\
\rowcolor{ablationBest}\ablationYes & \ablationYes & \ablationYes & \ablationYes & \ablationYes & \ablationYes & \textbf{55.73} & \textbf{\ablationGain{19.87}} \\
\bottomrule
}
\newsavebox{\ablationMeasureBox}
\setlength{\tabcolsep}{0pt}
\sbox{\ablationMeasureBox}{%
  \begin{tabular}{ccccccr@{\hspace{\tabcolsep}}l}
  \ablationRows
  \end{tabular}%
}
\setlength{\tabcolsep}{\dimexpr(\linewidth-\wd\ablationMeasureBox)/15\relax}
\begin{tabular}{ccccccr@{\hspace{\tabcolsep}}l}
\ablationRows
\end{tabular}

\captionsetup{font=footnotesize,skip=3pt}

\vspace{-10pt}

\label{tab:ablation_model}
\end{table}

%% file: sections/06_conclusion.tex
\section{Conclusion}

We presented \algname, a last-mile alignment for bridging navigation and manipulation, extending existing policy mobilization to joint base and arm alignment. \algname learns policy-compatible initialization states directly from policy demonstrations, without expensive policy rollouts or additional demonstrations. Its architecture integrates pretrained geometric and semantic pathways through multi-view and multi-modal fusion, with auxiliary depth and scene-flow supervision to enhance geometric understanding. We further introduce closed-loop search to iteratively predict and validate feasible initialization states. Extensive experiments demonstrate that \algname achieves higher manipulation success than direct policy execution and existing alignment methods in various simulation and real-world environments, while exhibiting stronger generalization to unseen scenes. Beyond improving individual task execution, \algname enables novel compositions of learned skills and language-conditioned execution control for frozen manipulation policies.

\para{Limitations and Future Work.}\algname relies on manipulation demonstrations to learn policy-compatible initialization states, limiting its applicability when demonstration coverage is sparse. Moreover, success rates remain modest on long-horizon composite tasks and unseen scenes, where alignment errors and manipulation failures can accumulate. Future work will explore pre-training using more diverse demonstrations, improving generalization across scene and robot variations, and utilizing online success and failure data to continuously improve the model.

%% file: sections/07_llm_usage.tex
\section*{LLM Usage Statement}
We used GPT-5.6-Sol, GPT-6.1-Sol, and GPT-6-Astra to assist method implementation, manuscript polishing, and figure preparation. 